\documentclass[11pt]{article}
\usepackage{amsmath}
\PassOptionsToPackage{hyperfootnotes=false}{hyperref}
\usepackage[preprint]{acl}
\usepackage{times}
\usepackage{latexsym}
\usepackage[T1]{fontenc}
\usepackage[utf8]{inputenc}
\usepackage{microtype}
\usepackage{graphicx}
\usepackage{array}
\usepackage{booktabs}
\usepackage{float}

\title{Do Vision-Language Models Get the Picture? \\ A Sparse AutoEncoder Study of Time Series Understanding}
\author{
  Ilya Kuleshov\thanks{Equal contribution.}\thanks{Correspondence: \href{mailto:i.kuleshov@applied-ai.ru}{\texttt{i.kuleshov@applied-ai.ru}}},
  Artyom Sabitov\textsuperscript{*},
  Evgenia Romanenkova,
  Alexey Zaytsev\\
  \normalfont Applied AI Institute}

\begin{document}
\raggedbottom
\maketitle
\begin{abstract}
Vision-language models (VLMs) have shown considerable promise in reasoning about time series through plots.
While plots make temporal patterns readily interpretable to humans, little is known about how VLMs represent these patterns internally.
Using sparse autoencoders, we identify interpretable features in the visual representations of three VLMs.
Features sensitive to local events such as spikes help locate anomalies in real time series.
For global properties such as trends and cycle shapes, simple classifiers based on feature activations outperform the VLMs themselves.
This gap motivates two intervention studies examining how the learned features influence VLMs’ answers to questions about time series.
Editing the representation of one patch can change whether a VLM reports a spike, while manipulating a single feature across the plot can steer its judgments about global patterns.
Furthermore, each model scores higher on TimeSeriesExam with a steering direction chosen for plot recognition alone.
\end{abstract}

\section{Introduction}

Vision-language models (VLMs) can answer questions about a time series more accurately when given a line plot than when given a sequence of numerical values~\citep{tsexam}.
Human readers can readily discern temporal patterns even in noisy curves~\citep{proma2026visual}.
How these patterns manifest themselves in the models' visual representations, however, remains an open question.

To examine what information reaches the language model, we turn to sparse autoencoders (SAEs), which reconstruct each activation vector from a small subset of learned features~\citep{gao}.
In VLMs, SAEs have revealed features sensitive to shape and color~\citep{patchsae}, and interventions on visual features can steer textual responses~\citep{pach2025sparse}.
Related work on time-series foundation models has identified features associated with trends and seasonality in numerical inputs~\citep{chronossae}.
Whether SAEs can isolate similar temporal features in VLMs’ representations of time-series plots remains unclear.
Finding them would let us compare the patterns a model encodes with those it reports and test whether steering improves accuracy.

We focus on patterns that we can vary independently in synthetic series.
They span two temporal scales, from local events such as spikes to global properties such as trend direction and cycle shape.
Our analysis of three VLMs yields three \mbox{main findings}.
\begin{itemize}
\setlength{\itemsep}{2pt}
\setlength{\parskip}{0pt}
\item \textbf{VLMs encode more temporal information than their answers reveal.}
On questions about global properties, simple classifiers based on SAE activations outperform the corresponding VLMs.
Features identified on synthetic plots can also indicate where anomalies occur in real time series.
\item \textbf{Interventions on SAE features can steer temporal judgments at both scales.}
To our knowledge, we are the first to demonstrate that interventions on individual SAE features can steer answers to questions about time series.
We identify features that contribute to local event detection and features whose manipulation improves the classification of global properties.
Effective steering features can coincide with reliable detectors or exhibit little selectivity for the corresponding patterns.
\item \textbf{Steering can transfer from recognizing a plot to interpreting it.}
To choose a single direction for each VLM, we ask only whether an image shows a line plot or a photograph.
Steering along these directions improves all three models’ accuracy on questions about the series without fine-tuning.
\end{itemize}

\section{Learning sparse features from plots}
\label{sec:semantic-features}

\begin{figure*}[t]
\centering
\includegraphics[width=\linewidth]{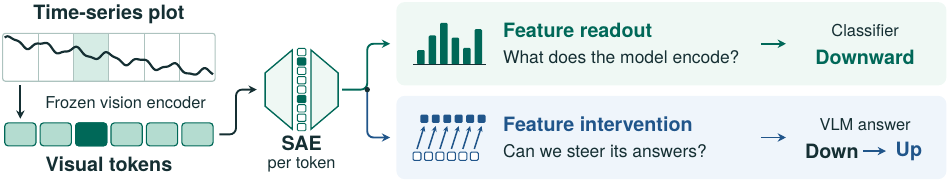}
\caption{\textbf{Overview of our approach.} We train a sparse autoencoder (SAE) on the visual tokens of a frozen VLM. Feature activations let us examine which temporal patterns the model encodes, while interventions on the visual tokens let us test how these features influence its answers.}
\label{fig:stage1}
\end{figure*}

To study how a model responds to a pattern, we need to measure when a feature activates and change its contribution to the model's input.
We do both at the visual tokens that enter the language model.
We draw each curve on a narrow strip so that the model divides the plot into a single row of patches.
Each token position corresponds to a known time interval (Figure~\ref{fig:stage1}), although the vision encoder can combine information across intervals.

Individual token coordinates are difficult to interpret.
Following prior work on visual features~\citep{patchsae}, we train a separate SAE on synthetic plots for each of three frozen VLMs (Qwen, Gemma, and LLaVA).
We subtract the mean embedding at each position to account for positional effects.
The SAE reconstructs each centered token as a weighted sum of at most 32 of its 10,240 learned decoder directions~\citep{gao}.
The weight of each direction gives the activation of the corresponding feature in that patch.

We use activations to identify temporal patterns (Section~\ref{sec:mechanistic-study}) and decoder directions to test how individual features influence answers (Section~\ref{sec:interventions}).
Appendix~\ref{app:stage1} describes training and evaluates how reconstruction alone preserves the original answers.

\section{Feature readouts}
\label{sec:mechanistic-study}

We examine what information about a time series reaches the language model through visual tokens. Using SAE activations, we identify temporal patterns, answer questions about plots, and locate anomalies in real series.

\subsection{Identifying temporal patterns}
\label{sec:feature-identification}
To discover features associated with different temporal concepts, we generate synthetic series in which a single temporal property is varied. The resulting contrasts cover trends, waveforms, and periodicity, together with local edits such as spikes, cutoffs, flips, scaling, and speed-ups.

Each feature is then scored from the unsigned SAE codes of the whole plot. For each concept, we rank all $10240$  features by discovery AUROC and keep the three highest-ranked features with AUROC above $0.5$. Details of series construction and feature scoring are given in Appendix~\ref{app:extra}.

\subsection{Reading answers from visual tokens}
\label{sec:feature-readout}

The SAE features selected on synthetic plots may reveal temporal patterns that the VLM does not report.
We test this possibility on 60 TimeSeriesExam questions about trends, cycle shapes, and anomalies.
In this subset, we can map every answer option to a pattern or its absence.
Given this mapping, a classifier uses the activations of the three features retained for each pattern to select the highest-scoring option.
We compare its accuracy with the VLM’s on the same plots and questions.

\begin{table}[!htbp]
\caption{Zero-shot TimeSeriesExam readout accuracy (\%) on a subset of 60 questions.}
\label{tab:feature-readout}
\centering
\footnotesize
\setlength{\tabcolsep}{2.4pt}
\begin{tabular}{@{}lr*{6}{r}@{}}
\toprule
& & \multicolumn{2}{c}{Qwen} & \multicolumn{2}{c}{Gemma} & \multicolumn{2}{c}{LLaVA}\\
\cmidrule(lr){3-4}\cmidrule(lr){5-6}\cmidrule(lr){7-8}
Task & $n$ & VLM & SAE & VLM & SAE & VLM & SAE\\
\midrule
Trend & 15 & 46.7 & 100.0 & 46.7 & 73.3 & 46.7 & 100.0 \\
Cycle shape & 21 & 85.7 & 90.5 & 57.1 & 95.2 & 71.4 & 90.5 \\
Anomaly & 24 & 50.0 & 58.3 & 50.0 & 62.5 & 58.3 & 33.3 \\
\midrule
Total & 60 & 61.7 & 80.0 & 51.7 & 76.7 & 60.0 & 70.0 \\
\bottomrule
\end{tabular}
\end{table}

Each classifier outperforms its corresponding VLM overall and on questions about both trends and cycle shapes (Table~\ref{tab:feature-readout}). This gap shows that a VLM’s visual tokens can retain enough information to identify a global pattern even when the model misclassifies it. On anomaly questions, the advantage holds for Qwen and Gemma but reverses for LLaVA.

\subsection{Locating anomalies in real series}
\label{sec:real-anomalies}

The series used for feature selection and those in TimeSeriesExam are synthetic.
To test whether the same features can locate real anomalies, we use 245 windows from KDD-TSAD~\citep{wu2021current}.
A prediction is correct if the selected patch overlaps the annotated anomaly.

To assess what the SAE adds, we compare its features with individual coordinates of the raw visual tokens.
Using the same synthetic plots, we rank the two sets separately by AUROC and retain the top three for each local pattern (Section~\ref{sec:feature-identification}).
Both methods select the patch with the highest score across the five patterns.

\begin{table}[!htbp]
\caption{Anomaly localization accuracy (\%) on 245 KDD-TSAD windows. The signal baseline selects the patch containing the largest absolute $z$-score. Chance is the mean fraction of patches that overlap the anomaly.}\label{tab:kdd-real}
\centering
\small
\setlength{\tabcolsep}{4pt}
\begin{tabular}{@{}lrrr@{}}
\toprule
Selection rule & Qwen & Gemma & LLaVA \\
\midrule
SAE features & 35.9 & 29.8 & 52.7 \\
Raw token coordinates & 30.6 & 33.9 & 41.2 \\
Largest absolute $z$-score & 32.7 & 34.3 & 34.3 \\
Chance (uniform) & 20.3 & 21.2 & 21.2 \\
\bottomrule
\end{tabular}
\end{table}

SAE features outperform raw token coordinates and the $z$-score baseline in Qwen and LLaVA but trail both in Gemma (Table~\ref{tab:kdd-real}).

\section{Feature interventions}
\label{sec:interventions}

SAEs also let us edit the visual representations we use to identify temporal patterns. With the plot held fixed, we test which features influence the model’s answers and whether steering can improve accuracy.

\subsection{Adding and removing evidence of a spike}
\label{sec:causal}

As in Section~\ref{sec:feature-identification}, we select five features, now at the patch level, that best distinguish spike patches from the others in 150 synthetic series.

We evaluate them on 100 held-out pairs of series that differ only by a spike. First, we transfer the activations of the chosen features from the spike patch to the corresponding clean patch's SAE code, reconstruct visual tokens, and ask the VLM if the series contains a spike. For comparison, we transfer the full SAE code of the spike patch. To remove evidence, we zero out the same five features across the spiked series and compare it to the SAE reconstruction. As controls, we remove five random features or the full SAE code of the spike patch.

\begin{table}[!ht]
\caption{Percentage of \emph{yes} answers to the spike question on 100 held-out pairs of clean and spiked series.}
\label{tab:steer}
\centering
\small
\setlength{\tabcolsep}{3pt}
\begin{tabular}{@{}lrrr@{}}
\toprule
Intervention & Qwen & Gemma & LLaVA\\
\midrule
\multicolumn{4}{@{}l}{\textit{Adding evidence to a clean series}}\\
Clean series (baseline) & 0 & 0 & 0\\
Copy five spike features & 10 & 0 & 7\\
Copy full SAE code of patch & 81 & 52 & 73\\
Spiked series (reference) & 90 & 88 & 84\\
\midrule
\multicolumn{4}{@{}l}{\textit{Removing evidence from a spiked series}}\\
SAE reconstruction (baseline) & 88 & 63 & 74\\
Remove five random features & 85 & 55 & 72\\
Remove five spike features & 81 & 22 & 64\\
Remove full SAE code of patch & 30 & 2 & 17\\
\bottomrule
\end{tabular}
\end{table}

As shown in Table~\ref{tab:steer}, copying the five spike features rarely makes the VLM report a spike. Removing them reduces detection more than removing random ones, although the effect is smaller than that of clearing the full patch code. This is consistent with prior findings that SAE features which reliably detect a concept may have limited influence on the model's output~\citep{arad2025saes}.

\subsection{Steering trend judgments}
\label{sec:trend-detectors-actuators}

A spike occupies a single patch. A trend spans the plot, so we shift all visual tokens in the same direction.
We test all three models at four series lengths, superimposing upward, flat, or downward trends on the same oscillation (Appendix~\ref{app:trend}).

Motivated by the spike results, we first select one SAE feature per target trend for its ability to elicit that answer.
We keep its signed shift fixed across lengths.
The shift reverses 71.1--100\% of initially correct judgments of the opposite trend, except when steering Gemma from upward to downward (Table~\ref{tab:trend-steering}, upper panel). Gemma's weak response to downward steering may reflect a target direction distributed across several features.

Next, we use gradients to rank SAE directions by their estimated effect on the log probability of the correct answer.
For each model, we select a single shift on the validation set and apply it to every test plot.
Accuracy improves in all three models at every series length (Table~\ref{tab:trend-steering}, lower panel, and Appendix~\ref{app:trend-search}).

\begin{table}[!ht]
\caption{Steering trend judgments. The upper panel reports the percentage of initially correct answers changed to the target using a separate shift for each target. The lower panel reports overall accuracy using a single shift per model selected for accuracy across series lengths.}
\label{tab:trend-steering}
\centering
\small
\setlength{\tabcolsep}{4pt}
\begin{tabular}{@{}lrrr@{}}
\toprule
& Qwen & Gemma & LLaVA\\
\midrule
\multicolumn{4}{@{}l}{\textit{Correct answers changed to the target (\%)}}\\
Flat $\to$ Up & 88.6 & 77.9 & 4.0\\
Down $\to$ Up & 98.8 & 100.0 & 71.1\\
Flat $\to$ Down & 38.4 & 0.0 & 1.7\\
Up $\to$ Down & 94.4 & 1.6 & 83.6\\
\midrule
\multicolumn{4}{@{}l}{\textit{Overall accuracy (\%)}}\\
No shift & 94.21 & 94.82 & 84.05\\
Gradient search & 99.22 & 99.15 & 97.36\\
\bottomrule
\end{tabular}
\end{table}

\subsection{Steering judgments of cycle shape}
\label{sec:cycle-steering}

We test all three models on triplets of sine, square, and sawtooth waves matched for period, phase, and noise.
On held-out plots, each of the nine leading detectors distinguishes its waveform from the other two with an area under the receiver operating characteristic curve (AUROC) above 0.988.

We shift all visual tokens along the decoder direction of the leading detector for each target waveform and compare this intervention with eight equal-norm shifts along directions with low waveform selectivity (Table~\ref{tab:cycle-steering}, upper panel).

In addition, we evaluate the three detectors, 64 random SAE directions, and the top 64 directions by the gradient criterion from the trend experiment.
For each set, we select the signed shift that maximizes validation accuracy and apply it to every test plot (Table~\ref{tab:cycle-steering}, lower panel).

\begin{table}[!h]
\caption{Cycle shape steering on 768 held-out plots. The upper panel gives equal weight to all six ordered pairs of distinct waveforms. The lower panel compares the shifts selected for accuracy with the original model.}
\label{tab:cycle-steering}
\centering
\small
\setlength{\tabcolsep}{4pt}
\begin{tabular}{@{}lrrr@{}}
\toprule
& Qwen & Gemma & LLaVA\\
\midrule
\multicolumn{4}{@{}l}{\textit{Correct answers changed to the target (\%)}}\\
Low-selectivity controls & 1.9 & 5.9 & 2.1\\
Target detector & 7.2 & 21.2 & 8.3\\
\midrule
\multicolumn{4}{@{}l}{\textit{Overall accuracy (\%)}}\\
No shift & 93.49 & 70.05 & 83.98\\
Detector search & 99.74 & 68.23 & 88.54\\
Random search & 98.18 & 74.35 & 90.76\\
Gradient search & 99.48 & 85.55 & 90.23\\
\bottomrule
\end{tabular}
\end{table}

Detectors outperform controls in all three models (Table~\ref{tab:cycle-steering}).
The sawtooth detector flips 38.6\% of correct square wave judgments in Qwen and 48.5\% in LLaVA to sawtooth, but none for sine waves.

Gradient search improves accuracy in all three models.
In Gemma, detectors frequently induce their target answers but yield no accuracy gain.
In Qwen and LLaVA, gradient search selects features with near-chance waveform discrimination (AUROC 0.497--0.506), which selectivity-based search would overlook.

\subsection{Steering with a plot recognition task}
\label{sec:steering}

Can a direction chosen to help a model recognize a plot also change how it answers questions about the series?
For each model, we train a second SAE on plots, grayscale photographs, and noise (Appendix~\ref{app:mixed-training}).
We ask whether an image shows a line plot or a photograph.
On genuine plots, we select the signed decoder direction that most increases the probability of the plot answer.

We hold this direction fixed and shift every visual token by 10\%, 20\%, or 30\% of the root mean square norm of the model's position-centered plot tokens (Appendix~\ref{app:steering-eval}).
At each strength, we compare the model's answers with its original answers on the same 328 TimeSeriesExam questions that require no absolute scale information.

\begin{table}[!htbp]
\caption{Answers changed out of 328 and accuracy gains in percentage points relative to the unmodified model at each shift strength.}
\label{tab:plot-strength}
\centering
\footnotesize
\setlength{\tabcolsep}{3pt}
\begin{tabular}{@{}lrrrrrr@{}}
\toprule
& \multicolumn{3}{c}{Answers changed} & \multicolumn{3}{c}{Accuracy gain}\\
\cmidrule(lr){2-4}\cmidrule(l){5-7}
Model & 10\% & 20\% & 30\% & 10\% & 20\% & 30\%\\
\midrule
Qwen & 10 & 26 & 34 & $+0.91$ & $+2.44$ & $+1.22$\\
Gemma & 10 & 22 & 33 & $+2.13$ & $+2.13$ & $+3.05$\\
LLaVA & 5 & 8 & 12 & $0.00$ & $+0.61$ & $+0.30$\\
\bottomrule
\end{tabular}
\end{table}

Stronger shifts change more answers in all three models (Table~\ref{tab:plot-strength}).
At both 20\% and 30\%, each model achieves higher accuracy.
Although the gains are modest, they arise from directions selected solely through plot recognition, without using any questions about temporal patterns.
Appendix~\ref{app:steering-eval} reports confidence intervals.

\section{Conclusion}

A VLM’s visual tokens can reveal the correct trend or cycle shape even when the model answers incorrectly.
In real time series, comparing SAE activations across patches helps locate anomalies.

We can also manipulate a single SAE feature to steer a VLM toward reporting a chosen trend or waveform.
Selecting interventions for accuracy improves classification of both properties without fine-tuning.

Finally, the task that guides steering can be considerably simpler than the task it improves.
Directions selected for plot recognition help all three models answer questions about the underlying time series more accurately.

\section{Limitations}

We restrict our study to single monochrome curves rendered in one row of patches, allowing us to associate each token position with a time interval.
Whether our findings generalize to other plot layouts or relationships between multiple series, such as time lags, remains unexplored.

We select 60 TimeSeriesExam questions for which each answer option maps directly to a temporal pattern or its absence.
Providing this mapping allows us to assess how accurately answers can be recovered from SAE activations alone.
How VLMs themselves interpret the questions and relate the encoded patterns to the answer options remains open.
Future work could trace how the influence of these patterns on model predictions evolves across layers and use this knowledge to guide more effective interventions.

Our exploratory study of plot recognition uses line plots and grayscale photographs.
These images differ in texture, background, and visual sparsity, so we cannot tell which cues the selected directions amplify.

\begingroup
\spaceskip=.25em plus .16em minus .08em
We study three VLMs of comparable size.
Whether larger models exhibit the same gap between the temporal patterns they encode and those they report remains open.
\par\endgroup

\begingroup
\spaceskip=.25em plus .16em minus .08em
\bibliography{references}
\endgroup
\appendix

\section{Related work}

\paragraph{Reading time series from plots.}
Recent work has explored the use of visual representations to enable VLMs to reason about time series.
\citet{daswani2024plots} compared visual and numerical representations of time series across synthetic and real-world tasks, finding that plots improved performance on tasks ranging from function identification to human activity recognition.
\citet{tsexam} introduced TimeSeriesExam, a benchmark covering temporal pattern recognition, anomaly detection, and causal reasoning, and evaluated how the input representation affects model performance.
Both studies assess the benefits of visual representations through the models' final answers.
Our work complements these evaluations by examining the information encoded in the visual tokens themselves.
By comparing feature-based classifiers with VLMs on the same plots and questions, we show that the models encode temporal patterns more reliably than their answers suggest.

\paragraph{Identifying and manipulating temporal features.}
Recent work has investigated how time-series foundation models represent temporal patterns and how these representations influence their predictions.
\citet{chronossae} identified SAE features associated with trends and seasonality in Chronos and examined how their removal affects forecast quality.
\citet{divo2026zeitgeist} further demonstrated that manipulating individual SAE features can steer numerical forecasts.
We extend this line of research to time-series question answering, investigating how interventions influence a model's interpretation of the observed series itself.
Time series offer a particularly appealing setting for studying model reasoning, as properties central to their interpretation, such as trend direction and cycle shape, can be precisely controlled during generation.
This allows us to test whether manipulating individual features can change a model's judgment about a known temporal property while leaving the underlying series unchanged.

\paragraph{Sparse autoencoders in vision-language models.}
When time series are presented as plots, temporal patterns must be recovered from visual representations.
\citet{patchsae} introduced PatchSAE to identify features sensitive to visual properties such as shape and color and to localize their activations to individual image patches.
Interventions on such features can steer the textual responses of VLMs~\citep{pach2025sparse} and elicit descriptions of the visual concepts they represent~\citep{ferrando2026visual}.
SAE-guided steering has also been used to mitigate hallucinations~\citep{hua-etal-2025-steering}.
Particularly relevant to our study, \citet{nooralahzadeh2026arbitration} showed that VLMs can encode visual attributes even when they report them incorrectly and that SAE-guided interventions can improve visual grounding.
We investigate this discrepancy in time-series reasoning, where controlled variations of individual temporal properties allow us to examine how reliably a feature detects a pattern, how strongly it influences the model's answer, and whether manipulating it improves accuracy.

\paragraph{Selecting sparse features for steering.}
The properties that make a feature a reliable detector may offer limited guidance for steering.
\citet{arad2025saes} showed that features that reliably detect a concept in language models often have little influence on the generated text.
In CorrSteer, \citet{cho2026corrsteer} first identify features whose activations during generation correlate with correct answers, then test whether amplifying them improves performance.
Our experiments distinguish steering a model toward a particular answer from improving its accuracy across all classes.
In Gemma, the strongest waveform detectors often induce the target answer, yet restricting the search to these detectors yields no accuracy gain.
Searching over directions ranked by their estimated effect on the log probability of the correct answer improves accuracy by 15.5 percentage points~(Table~\ref{tab:cycle-steering}).

\paragraph{Transfer of steering across tasks.}
Steering directions learned for one task can also benefit other tasks.
\citet{tang2025cross} demonstrated that activation differences induced by few-shot examples can improve language model performance across domains and languages.
\citet{gan-etal-2026-textual} established that steering can transfer across modalities, using directions derived from textual representations of counting and spatial relationships to improve performance on corresponding visual tasks.
We investigate whether steering can transfer between tasks that require different levels of understanding of the same input.
Recognizing an image as a time-series plot requires no knowledge of the underlying temporal patterns.
Nevertheless, directions selected solely through plot recognition yield modest accuracy gains on time-series reasoning questions across all three VLMs.

\section{Learning features from plots}
\label{app:stage1}

\paragraph{Models and rendering.}
We use Qwen3.5-4B (Qwen), Gemma 4 E4B IT (Gemma), and LLaVA OneVision 2.5 4B (LLaVA).
We z-score each time series, clip at $\pm5$, and render it at one horizontal pixel per sample with a one-pixel black stroke, two-pixel vertical margins, and a white background. We use antialiased rasterization and right-pad with white to an integer number of native visual cells. The cells are 32 pixels wide for Qwen and 48 pixels wide for Gemma and LLaVA. The resulting image has one row of native visual tokens. Image resizing is disabled. The projected embeddings supplied to the language model have 2,560 dimensions for each backbone.

\paragraph{Training corpus and objective.}
The synthetic corpus contains one million TimeSeriesExam-style series~\citep{tsexam}, with a requested length of 1,024 samples. We preserve realized lengths. The training and validation splits contain 979,946 and 20,054 series, respectively. Each TopK SAE~\citep{gao} has 10,240 features, at most 32 active per token, and unit-norm decoder columns.
We minimize mean squared reconstruction error in one pass through the training data with 64 series per update.
We use AdamW with learning rate $3\times10^{-4}$, zero weight decay, gradient-norm clipping at one, and seed 42.

\paragraph{SAE architecture and position centering.}
For a projected embedding $x_t$ at position $t$, we subtract a fixed position-dependent mean $\mu_t$ to account for positional effects, such as those at the strip boundaries. We compute the sparse code $z_t$ and reconstruction $\hat{x}_t$ as
\begin{align}
 z_t &= \operatorname{TopK}_{32}^{+}(W(x_t-\mu_t)+a),\\
 \hat{x}_t &= \mu_t+D z_t,
\end{align}
where $W$ and $a$ are the encoder weights and bias, and the columns of $D$ are the learned feature directions. The positive TopK operator retains up to 32 positive activations and sets all other coordinates to zero.

We estimate position means from 4,096 sampled training groups of two series each. The first and last token columns and singleton strips have separate bins, while the interior columns are mapped to 30 relative-position bins. Empty bins use the overall mean of the sampled training tokens. Each token corresponds to an interval of the plotted series. We evaluate each SAE using the fixed centers accompanying its checkpoint.

\subsection{Reconstruction fidelity}
\label{sec:passport}

After training, we check how much reconstruction alone changes the visual embeddings and the model's answers. We compare TimeSeriesExam accuracy on the original plots with accuracy after the visual tokens are replaced by their SAE reconstruction, as well as how often the two variants choose the same answer. Explained variance and cosine similarity between the centered tokens and their centered reconstructions complete the comparison.

\begin{table}[!ht]
\caption{SAE reconstruction fidelity and its effect on VLM answers to 496 single-series TimeSeriesExam questions.}
\centering
\small
\begin{tabular}{lccc}
\toprule
 & Qwen & Gemma & LLaVA \\
\midrule
Explained variance & 0.945 & 0.893 & 0.913 \\
Cosine similarity & 0.969 & 0.944 & 0.952 \\
Original VLM & 52.0\% & 46.4\% & 53.0 \% \\
SAE reconstruction & 51.6\% & 46.6\% & 52.8 \% \\
Letter agreement & 96.2 \% & 95.4\% & 97.8 \% \\
\bottomrule
\end{tabular}
\label{tab:passport}
\end{table}

With at most 32 active features per token, SAE reconstruction leaves more than 95\% of each model’s answers unchanged on this subset (Table~\ref{tab:passport}). Accuracy changes by less than half a percentage point in all three models.

\section{Feature discovery and classification}
\label{app:extra}
For each of the 11 temporal concepts, we generate 80 independent base series and use the same renderer as in SAE training.
Trend series differ by a linear, exponential, or logarithmic trend on a noisy base; on half the bases, we also include a sine component. Waveform series share period, phase, and noise and differ only in the plotted shape. Periodicity contrasts a sine wave with white noise. Spike and cutoff edits occupy one visual token, whereas flip, scale, and speed-up edits replace a contiguous segment.

Each feature is scored from the unsigned SAE codes of the whole plot. Trend, waveform, and speed-up use the mean activation across the $T$ visual tokens, while the rest use the maximum activation. Table~\ref{tab:discovery-auroc} reports the discovery AUROC of the top-1 highest-ranked feature for each concept. The clearest discovery associations, with AUROC near \(1\), are sine, square wave, sawtooth, and periodicity in all three models.

\begin{table}[!htbp]
\caption{Discovery AUROC of the highest-ranked SAE feature for each temporal concept on synthetic series.}
\label{tab:discovery-auroc}
\centering
\small
\setlength{\tabcolsep}{4pt}
\begin{tabular}{@{}lccc@{}}
\toprule
Concept & Qwen & Gemma & LLaVA \\
\midrule
Upward trend & 0.998 & 0.809 & 0.890 \\
Downward trend & 0.990 & 0.914 & 0.986 \\
Sine & 1.000 & 1.000 & 1.000 \\
Square wave & 0.999 & 0.999 & 1.000 \\
Sawtooth wave & 1.000 & 1.000 & 1.000 \\
Local period & 1.000 & 1.000 & 1.000 \\
Local spike & 0.993 & 0.962 & 0.993 \\
Local cutoff & 0.905 & 0.904 & 1.000 \\
Local scale & 0.907 & 0.814 & 0.926 \\
Local flip & 0.909 & 0.775 & 0.877 \\
Local speed-up & 0.992 & 0.737 & 0.956 \\
\bottomrule
\end{tabular}
\end{table}

\section{Spike interventions}
\label{app:spikes}

\paragraph{Synthetic series.}
Each clean series has 1024 samples and combines a linear trend, a sine wave, and Gaussian noise.
The spiked version adds a single Gaussian spike of random sign and amplitude 4--6.5 standard deviations inside one interior patch.
We use 150 spiked series for feature selection and a separate set of 100 clean and spiked pairs for evaluation.

\paragraph{Feature selection on patch-level.}
The selection in Section~\ref{sec:feature-identification} pools activations over the whole plot, whereas the intervention requires features that respond at the spike location.
We therefore pool all patches of the 150 selection series and compute, for each feature active on at least one spike patch, the AUROC for separating spike patches from all other patches.
The five highest-ranked features are used in the main experiments (Table~\ref{tab:spike-controls}).

\paragraph{Adding evidence.}
The VLM answers the question ``Does this time series contain a sharp sudden spike anomaly?'' with \emph{yes} or \emph{no}.
We take the more likely of the two answers and also record the log-odds of \emph{yes}.

We start from the SAE code of the clean patch at the spike location.
For each selected feature active in the spike patch, we copy its activation into this code and then keep the 32 largest activations to respect the SAE sparsity budget.
Copying all active features follows the same procedure, while copying the full SAE code replaces the clean code entirely.
All visual tokens are then reconstructed from their SAE codes.

As a reference without the SAE, we insert the original spike patch token into the original tokens of the clean series.
Inserting its reconstruction instead shows how much information the SAE loses at this patch.

\begin{table}[!htbp]
\caption{The five selected spike features in rank order, the mean number of them active in the spike patch, and the mean log-odds of a \emph{yes} answer before intervention.}
\label{tab:spike-controls}
\centering
\small
\setlength{\tabcolsep}{4pt}
\begin{tabular}{@{}lrrr@{}}
\toprule
& Qwen & Gemma & LLaVA\\
\midrule
Feature 1 & 5199 & 4322 & 8449\\
Feature 2 & 6891 & 9372 & 670\\
Feature 3 & 9006 & 7740 & 4174\\
Feature 4 & 9036 & 5906 & 442\\
Feature 5 & 8722 & 6421 & 2473\\
Mean active features & 4.81 & 4.19 & 4.75\\
\midrule
Clean log-odds & $-1.41$ & $-9.07$ & $-2.56$\\
Spike log-odds & $+2.43$ & $+5.52$ & $+1.88$\\
\bottomrule
\end{tabular}
\end{table}

\paragraph{Removing evidence.}
We zero out the five selected features in every patch of the spiked series and reconstruct all tokens.
On average, at least one of these features is active in 4.6, 6.4, and 3.0 patches for Qwen, Gemma, and LLaVA.
Removing the full SAE code zeroes out all features of the spike patch only.

\paragraph{Controls.}
Random features are sampled from the other features that were active on spike patches during selection.
For addition, they receive the same activations as the copied spike features; for removal, they are zeroed out across the plot.
In both cases, the change of each token is rescaled to match the norm of the change caused by the corresponding spike-feature edit.
We use three random draws and take the majority answer.
As an additional control, we replace the clean patch code with the code at the same position in another clean series.

\begin{table}[!htbp]
\caption{Percentage of \emph{yes} answers for additional interventions on the clean series. Baselines are given in Table~\ref{tab:steer}. The response generally grows with the number of copied features and exceeds the matched random controls.}
\label{tab:spike-writes}
\centering
\small
\setlength{\tabcolsep}{3pt}
\begin{tabular}{@{}>{\raggedright\arraybackslash}p{0.54\linewidth}rrr@{}}
\toprule
Condition & Qwen & Gemma & LLaVA \\
\midrule
Copy original spike patch token & 83 & 78 & 85 \\
Copy reconstructed spike patch token & 76 & 52 & 73 \\
\midrule
Copy one spike feature & 5 & 0 & 0 \\
Copy ten spike features & 23 & 1 & 15 \\
Copy all active features & 74 & 19 & 66 \\
\midrule
Random control for five features & 0 & 0 & 0 \\
Random control for all active features & 6 & 0 & 38 \\
Code from another clean series & 0 & 0 & 0 \\
\bottomrule
\end{tabular}
\end{table}

\paragraph{Additional results.} Relative to the random control, copying the five spike features increases the log-odds of \emph{yes} by 0.44, 0.20, and 0.87 in Qwen, Gemma, and LLaVA, while removing them decreases the log-odds by 0.44, 3.37, and 0.25, respectively.

\section{Trend experiments}
\label{app:trend}

\paragraph{Matched triplets.}
For each model, we use the plot-only SAE from Section~\ref{sec:semantic-features}.
Each triplet shares an oscillatory signal across upward, downward, and flat linear trends. The oscillation has peak amplitude $3$--$6\%$ of the range of the corresponding nonzero trend.
After normalization, the four lengths of 128, 256, 512, and 1,024 samples produce four image widths.

At each length we use the same series for all three models.
Both experiments share the search and validation sets (64 and 16 triplets, respectively).
We use a separate test set of 256 triplets for each experiment.
We ask each model to answer with a single letter and take the highest of the three logits for A (upward), B (flat), and C (downward).

\paragraph{Intervention.}
For each plot, we compare the original visual tokens $h_t$ at the input to the language model with those obtained by shifting each token at position $t$ along a single decoder direction,
\begin{equation}
h_t^{(0)}=h_t,\qquad h_t^{(j)}=h_t+\alpha d_j,
\end{equation}
where $d_j$ is the unit vector in the direction of the decoder column for feature $j$.
We apply the same shift to all visual tokens regardless of whether the feature is active.

\paragraph{Calibration.}
For each model, we pool the activations of the 32 most active features at each token in the search set across all four lengths.
We take the 90th percentile of the absolute values of the nonzero activations as the unit of shift,
{\small
\begin{equation}
\alpha_{\mathrm{cal}}=Q_{0.9}\!\left(|z_{i,t,j}|\mid z_{i,t,j}\ne 0\right),
\qquad \alpha=m\alpha_{\mathrm{cal}}.
\end{equation}
}
Here $z_{i,t,j}$ is the activation of feature $j$ at token $t$ of plot $i$.
The values of $\alpha_{\mathrm{cal}}$ are 0.6466 for Qwen, 4.7184 for Gemma, and 1.5855 for LLaVA.

\paragraph{Selecting actuators.}
At each length we take one correctly classified plot per class from the search set.
We test all 10,240 decoder directions at $m\in\{\pm1,\pm2,\pm3,\pm4\}$.
We select candidates by the frequency of the target answer and the difference between its logit and the larger of the other two logits.

For each class in the validation set, we average the fraction of target answers among initially correct responses across lengths.
We select the feature and shift that maximize the smallest of the three fractions.

\paragraph{Answer order.}
We repeat each intervention for all six permutations of the answer choices.
Tables~\ref{tab:trend-qwen-up}--\ref{tab:trend-llava-down} report transitions for the original order and pooled over all six orders.
For each order, we count only initially correct answers.

\begin{table}[H]
\renewcommand{\thetable}{\thesection1a}
\caption{Qwen, feature \#1070. Upward target, $\alpha=+2.5864$.}
\label{tab:trend-qwen-up}
\centering
\footnotesize
\setlength{\tabcolsep}{3pt}
\begin{tabular}{@{}rcccc@{}}
\toprule
& \multicolumn{2}{c}{Original order} & \multicolumn{2}{c}{All six orders} \\
\cmidrule(lr){2-3}\cmidrule(l){4-5}
Series & Flat & Down & Flat & Down \\
length & to up & to up & to up & to up \\
\midrule
128 & 173/256 & 238/248 & 1235/1536 & 1389/1414 \\
256 & 244/256 & 246/247 & 1505/1536 & 1291/1292 \\
512 & 245/256 & 206/206 & 1512/1536 & 946/946 \\
1024 & 245/256 & 218/218 & 1499/1536 & 986/986 \\
\midrule
\textbf{Total} & 907/1024 & 908/919 & 5751/6144 & 4612/4638 \\
\bottomrule
\end{tabular}
\end{table}

\begin{table}[H]
\renewcommand{\thetable}{\thesection1b}
\caption{Qwen, feature \#6367. Downward target, $\alpha=+2.5864$.}
\label{tab:trend-qwen-down}
\centering
\footnotesize
\setlength{\tabcolsep}{3pt}
\begin{tabular}{@{}rcccc@{}}
\toprule
& \multicolumn{2}{c}{Original order} & \multicolumn{2}{c}{All six orders} \\
\cmidrule(lr){2-3}\cmidrule(l){4-5}
Series & Flat & Up & Flat & Up \\
length & to down & to down & to down & to down \\
\midrule
128 & 138/256 & 246/247 & 560/1536 & 1437/1508 \\
256 & 151/256 & 247/250 & 660/1536 & 1234/1517 \\
512 & 80/256 & 202/221 & 265/1536 & 836/1420 \\
1024 & 24/256 & 214/245 & 89/1536 & 895/1502 \\
\midrule
\textbf{Total} & 393/1024 & 909/963 & 1574/6144 & 4402/5947 \\
\bottomrule
\end{tabular}
\end{table}

\begin{table}[H]
\renewcommand{\thetable}{\thesection1c}
\caption{Gemma, feature \#5962. Upward target, $\alpha=-18.8735$.}
\label{tab:trend-gemma-up}
\centering
\footnotesize
\setlength{\tabcolsep}{3pt}
\begin{tabular}{@{}rcccc@{}}
\toprule
& \multicolumn{2}{c}{Original order} & \multicolumn{2}{c}{All six orders} \\
\cmidrule(lr){2-3}\cmidrule(l){4-5}
Series & Flat & Down & Flat & Down \\
length & to up & to up & to up & to up \\
\midrule
128 & 152/243 & 169/169 & 815/1479 & 1224/1246 \\
256 & 191/256 & 203/203 & 867/1535 & 1337/1337 \\
512 & 215/256 & 244/244 & 1105/1536 & 1469/1469 \\
1024 & 230/256 & 245/245 & 1240/1536 & 1436/1437 \\
\midrule
\textbf{Total} & 788/1011 & 861/861 & 4027/6086 & 5466/5489 \\
\bottomrule
\end{tabular}
\end{table}

\begin{table}[H]
\renewcommand{\thetable}{\thesection1d}
\caption{Gemma, feature \#3350. Downward target, $\alpha=-14.1551$.}
\label{tab:trend-gemma-down}
\centering
\footnotesize
\setlength{\tabcolsep}{3pt}
\begin{tabular}{@{}rcccc@{}}
\toprule
& \multicolumn{2}{c}{Original order} & \multicolumn{2}{c}{All six orders} \\
\cmidrule(lr){2-3}\cmidrule(l){4-5}
Series & Flat & Up & Flat & Up \\
length & to down & to down & to down & to down \\
\midrule
128 & 0/243 & 15/256 & 13/1479 & 118/1536 \\
256 & 0/256 & 1/256 & 2/1535 & 9/1536 \\
512 & 0/256 & 0/256 & 0/1536 & 1/1536 \\
1024 & 0/256 & 0/256 & 0/1536 & 0/1536 \\
\midrule
\textbf{Total} & 0/1011 & 16/1024 & 15/6086 & 128/6144 \\
\bottomrule
\end{tabular}
\end{table}

\begin{table}[H]
\renewcommand{\thetable}{\thesection1e}
\caption{LLaVA, feature \#4750. Upward target, $\alpha=+6.3418$.}
\label{tab:trend-llava-up}
\centering
\footnotesize
\setlength{\tabcolsep}{3pt}
\begin{tabular}{@{}rcccc@{}}
\toprule
& \multicolumn{2}{c}{Original order} & \multicolumn{2}{c}{All six orders} \\
\cmidrule(lr){2-3}\cmidrule(l){4-5}
Series & Flat & Down & Flat & Down \\
length & to up & to up & to up & to up \\
\midrule
128 & 4/256 & 67/184 & 26/1536 & 317/750 \\
256 & 30/256 & 132/222 & 227/1536 & 601/1000 \\
512 & 5/256 & 159/170 & 79/1536 & 490/528 \\
1024 & 2/256 & 209/221 & 78/1536 & 774/810 \\
\midrule
\textbf{Total} & 41/1024 & 567/797 & 410/6144 & 2182/3088 \\
\bottomrule
\end{tabular}
\end{table}

\begin{table}[H]
\renewcommand{\thetable}{\thesection1f}
\caption{LLaVA, feature \#6043. Downward target, $\alpha=+6.3418$.}
\label{tab:trend-llava-down}
\centering
\footnotesize
\setlength{\tabcolsep}{3pt}
\begin{tabular}{@{}rcccc@{}}
\toprule
& \multicolumn{2}{c}{Original order} & \multicolumn{2}{c}{All six orders} \\
\cmidrule(lr){2-3}\cmidrule(l){4-5}
Series & Flat & Up & Flat & Up \\
length & to down & to down & to down & to down \\
\midrule
128 & 0/256 & 150/249 & 1/1536 & 652/1484 \\
256 & 2/256 & 186/213 & 4/1536 & 1064/1274 \\
512 & 0/256 & 162/162 & 1/1536 & 1046/1049 \\
1024 & 15/256 & 143/143 & 41/1536 & 849/872 \\
\midrule
\textbf{Total} & 17/1024 & 641/767 & 47/6144 & 3611/4679 \\
\bottomrule
\end{tabular}
\end{table}

\subsection{Selecting directions for accuracy}
\label{app:trend-search}

\paragraph{Gradient search.}
For each series length, we estimate how a shift along decoder direction $d_j$ changes the log probability of the correct answer.
We sum the gradients over visual tokens and average the projections over the $N=192$ plots in the search set,
\begin{equation}
S_j=\frac{1}{N}\sum_{i=1}^{N}
\left\langle \sum_{t=1}^{T}\nabla_{h_{i,t}}\log p_i(y_i),\,d_j\right\rangle .
\end{equation}
Here $p_i(y_i)$ is the probability of the correct letter computed from the three answer logits.
We retain features that rank among the top 64 by $|S_j|$ at all four lengths.
This leaves 12 features for Qwen, 26 for Gemma, and 30 for LLaVA.

\paragraph{Calibration.}
For each length $L$ and class $c$ (upward or downward), we select the feature $j_{c,L}$ whose activation frequency in that class exceeds its highest frequency in either of the other two classes by the largest margin.
We measure frequency as the fraction of tokens for which the feature is positive and among the 32 most active features.
We average the shift scale across the four lengths,
{\small
\begin{equation}
\begin{aligned}
\bar\alpha &= \frac{1}{4}\sum_L 0.75
\sum_{c\in\{\uparrow,\downarrow\}}
q_{c,L}\lVert D_{:,j_{c,L}}\rVert_2,\\
\alpha &\in\bar\alpha\cdot\left\{\pm\tfrac{1}{3},\,\pm\tfrac{2}{3},\,\pm1\right\}.
\end{aligned}
\end{equation}
}
Here $q_{c,L}$ is the 90th percentile of the selected feature's positive activations on search plots of class $c$ and length $L$, and $D_{:,j_{c,L}}$ is the corresponding decoder column before normalization.

\paragraph{Selecting the shift.}
For each feature we test all six shifts.
We select the feature and shift that maximize the minimum validation accuracy across the four lengths.
We break ties in favor of higher overall accuracy, then higher mean log probability of the correct answer, and finally the smaller absolute shift.

\begin{table}[H]
\renewcommand{\thetable}{\thesection2}
\caption{Correct answers before $\to$ after steering on 768 test plots at each length.}
\label{tab:trend-shared-accuracy}
\centering
\footnotesize
\setlength{\tabcolsep}{3pt}
\begin{tabular}{@{}rccc@{}}
\toprule
Model & Qwen & Gemma & LLaVA \\
ID & 1928 & 3350 & 5385 \\
$\alpha$ & $+0.8192$ & $-5.7868$ & $+1.7157$ \\
\midrule
128 & $739\to 759$ & $689\to 743$ & $702\to 757$ \\
256 & $752\to 768$ & $710\to 768$ & $694\to 758$ \\
512 & $689\to 756$ & $756\to 768$ & $593\to 735$ \\
1024 & $714\to 765$ & $758\to 767$ & $593\to 741$ \\
\midrule
\textbf{Total} & $2894\to 3048$ & $2913\to 3046$ & $2582\to 2991$ \\
\bottomrule
\end{tabular}
\end{table}

\section{Cycle shape experiments}
\label{app:cycles}

\paragraph{Matched triplets.}
We draw a period uniformly from either 50--70 or 80--100 samples and a phase uniformly over one cycle.
We generate 1,024 samples of a sine wave, a square wave with equal high and low intervals, and a rising sawtooth.
We scale each waveform to unit root mean square amplitude before adding the same Gaussian white noise to all three.
We balance the four combinations of period range and noise standard deviation (0.05 or 0.25).

All three models see the same 64 triplets for search and calibration, 32 for validation, and 256 for testing.
We ask the TimeSeriesExam question about the primary cyclic pattern with the three waveform options.
We keep the option order fixed within each triplet and distribute the six orders as evenly as possible across triplets in each split.
We score the answer letters using 32-bit floating-point inference.

\subsection{Which answers change?}
\label{app:cycle-targets}

We first check that the nine waveform detectors in Table~\ref{tab:discovery-auroc} remain selective on the new plots.
Each has a test AUROC above 0.988 for its own class against the other two.
We use the calibration rule in Appendix~\ref{app:trend}, averaging over the three waveform detectors in each model.
The resulting $\alpha_{\mathrm{cal}}$ is 1.329 for Qwen, 15.917 for Gemma, and 3.133 for LLaVA.
These shifts amount to 33.1\%, 65.4\%, and 44.9\% of the root mean square norm of the centered tokens, respectively.
For target detector $j$ we add $\alpha_{\mathrm{cal}}d_j$ to every original token, where $d_j$ is its unit decoder direction.

\begin{table}[!htbp]
\caption{Changes to the target waveform at the calibrated strength. Denominators count initially correct answers for the source waveform.}
\label{tab:cycle-pairs}
\centering
\footnotesize
\setlength{\tabcolsep}{3pt}
\begin{tabular}{@{}llrrr@{}}
\toprule
Source & Target & Qwen & Gemma & LLaVA\\
\midrule
Sine & Square & 9/256 & 14/253 & 0/255\\
Sine & Sawtooth & 0/256 & 62/253 & 0/255\\
Square & Sine & 0/207 & 38/200 & 0/134\\
Square & Sawtooth & 80/207 & 1/200 & 65/134\\
Sawtooth & Sine & 0/255 & 15/85 & 0/256\\
Sawtooth & Square & 3/255 & 51/85 & 4/256\\
\bottomrule
\end{tabular}
\end{table}

The highest rate of change is from sawtooth to square in Gemma and from square to sawtooth in Qwen and LLaVA (Table~\ref{tab:cycle-pairs}).
In all three models the mean rate of change toward the target increases with the size of the positive shift.
At one third and two thirds of the calibrated strength, respectively, the rates are 2.2\% and 3.4\% for Qwen, 4.0\% and 10.1\% for Gemma, and 2.5\% and 5.2\% for LLaVA.
Reversing the full shift gives 0.0\%, 4.4\%, and 0.0\%, respectively.

\paragraph{Detector selection.}
We also select detectors by the class difference in firing frequency used for trends (Appendix~\ref{app:trend}).
At the same calibrated strength, the mean rates of change toward the target are 3.0\% for Qwen, 21.2\% for Gemma, and 8.2\% for LLaVA.
In Gemma the two selection rules identify the same three features.

\paragraph{Control directions.}
On the search set we retain active features whose class firing frequencies differ by at most five percentage points and whose AUROCs lie between 0.4 and 0.6 for all three classes.
We exclude detectors selected by either rule.
For each target, we sample eight of the 16 remaining features closest to the detector in overall firing frequency, without reusing controls.
We average their rates of change toward the target at the same shift norm.
These controls still fire less often than the detectors.
For example, Qwen's square wave detector fires on 41.8\% of tokens and its controls average 3.4\%.
As a separate check, we use the closest other feature by firing frequency regardless of selectivity.
The mean rates of change toward the target are then 0.1\% for Qwen, 5.1\% for Gemma, and 3.6\% for LLaVA.

\paragraph{Robustness to answer order.}
On 64 test triplets we repeat the three detector shifts at full strength under all six option orders, normalizing probabilities over the three answer letters.
On sine and square waves, amplifying the sawtooth detector increases the mean probability of the sawtooth answer in Qwen and LLaVA for every assigned letter.
In Gemma, the effect concentrates on option A ($+25.4$ percentage points, compared with $-0.5$ for B and $-0.2$ for C).

\paragraph{Inducing waveform responses on noise.}
We add a fourth option, \emph{No Pattern at all}, and present the 64 noise traces from these triplets without any waveform.
Amplifying the square wave detector reduces Qwen's selection of this option from 38 to four responses, showing that the shift can elicit waveform judgments on noise alone.
Gemma and LLaVA choose this option on 15 and two traces, respectively, before steering.

\subsection{Which directions improve accuracy?}
\label{app:cycle-accuracy}

We apply the ranking and six signed strengths from Appendix~\ref{app:trend-search} to the waveform task.
The random search draws 64 features uniformly without replacement from the full dictionary.
Within each candidate set we select the shift with the highest validation accuracy, breaking ties by mean log probability of the correct answer.
We keep the selected nonzero shift even if it fails to improve on the unmodified model.

\begin{table}[!htbp]
\caption{Selected waveform interventions. Each entry gives the feature index and the signed multiple of $\alpha_{\mathrm{cal}}$ used for all 768 test plots.}
\label{tab:cycle-directions}
\centering
\footnotesize
\setlength{\tabcolsep}{3pt}
\begin{tabular}{@{}lccc@{}}
\toprule
Search & Qwen & Gemma & LLaVA\\
\midrule
Detectors & $2820\ (+2/3)$ & $3781\ (-1/3)$ & $346\ (-1)$\\
Random & $2973\ (+1)$ & $8449\ (-2/3)$ & $9775\ (-1)$\\
Gradient & $8884\ (+1)$ & $9387\ (+1)$ & $3843\ (-1)$\\
\bottomrule
\end{tabular}
\end{table}

Qwen's square wave detector ranks first by the gradient criterion.
The gradient search selects a different feature (Table~\ref{tab:cycle-directions}) because both shifts classify all 96 validation plots correctly and feature \#8884 gives a higher mean log probability to the correct answer.
In Gemma and LLaVA, none of the three detectors ranks among the top 64.

How well do the features selected by gradient search detect waveforms?
In Qwen and LLaVA their test AUROCs lie between 0.497 and 0.506 for all three classes.
Gemma's selected feature has an AUROC of 0.786 for sawtooth waves.
Shifting along its decoder direction increases the number of correctly classified sawtooth waves from 85 to 196 out of 256.

\paragraph{Comparison with class calibration.}
We fit one constant offset per waveform and add it to the corresponding answer logit on every plot.
The offsets sum to zero and minimize cross-entropy on the search set.
Gradient steering outperforms this calibration baseline by 1.56 percentage points in both Qwen and LLaVA and by 12.24 points in Gemma.

\begin{table}[!htbp]
\caption{Paired differences in percentage points with 95\% bootstrap intervals. The first comparison measures changes to the target. The last two measure accuracy.}
\label{tab:cycle-intervals}
\centering
\footnotesize
\setlength{\tabcolsep}{3pt}
\begin{tabular}{@{}lccc@{}}
\toprule
& Qwen & Gemma & LLaVA\\
\midrule
\multicolumn{4}{@{}l}{\textit{Target detector minus low-selectivity controls}}\\
Difference & 5.3 & 15.3 & 6.3\\
Interval & $[4.3,6.4]$ & $[13.3,17.3]$ & $[5.1,7.5]$\\
\midrule
\multicolumn{4}{@{}l}{\textit{Gradient search minus no shift}}\\
Difference & 6.0 & 15.5 & 6.3\\
Interval & $[4.4,7.7]$ & $[13.0,17.8]$ & $[4.3,8.2]$\\
\midrule
\multicolumn{4}{@{}l}{\textit{Gradient search minus random search}}\\
Difference & 1.3 & 11.2 & $-0.5$\\
Interval & $[0.5,2.2]$ & $[8.7,13.7]$ & $[-1.8,0.8]$\\
\bottomrule
\end{tabular}
\end{table}

We resample the 256 test triplets 10,000 times, keeping all predictions for a triplet together and recomputing each difference (Table~\ref{tab:cycle-intervals}).
The intervals reflect variation across triplets conditional on the directions and controls selected for each model.

\paragraph{Generalization of waveform steering.}
We test the shifts selected on individual waveforms on two further tasks, keeping the direction and strength fixed for each model.

For the first task, we ask which waveform dominates a mixture of all three.
In 64 new triplets, each component has a period of 75 samples and an independent phase.
We draw the dominant amplitude uniformly from 4 to 6 and the other two from 0.1 to 0.5, then divide all amplitudes by the dominant one before adding noise.

In TimeSeriesExam, 12 questions ask about the primary pattern and nine ask which component dominates a mixture.
We rerun each unmodified model in the same batches of four as its steered counterpart.
Qwen and Gemma each answer one more question correctly in this baseline run than in Table~\ref{tab:feature-readout}.

\begin{table}[!htbp]
\caption{Correct answers before and after the same waveform shift in each model.}
\label{tab:waveform-transfer}
\centering
\footnotesize
\setlength{\tabcolsep}{1.8pt}
\begin{tabular}{@{}lrccc@{}}
\toprule
Task & $n$ & Qwen & Gemma & LLaVA\\
\midrule
Mixtures & 192 & $148\to148$ & $125\to152$ & $141\to139$\\
TimeSeriesExam & 21 & $19\to17$ & $13\to16$ & $15\to15$\\
\bottomrule
\end{tabular}
\end{table}

Gemma gains 27 correct answers on mixtures and three on TimeSeriesExam, making it the only model to improve on both tasks (Table~\ref{tab:waveform-transfer}).
The 21 TimeSeriesExam questions provide descriptive evidence of transfer.

\section{Learning features from plots and other images}
\label{app:mixed-training}

\paragraph{Matching the images.}
For each VLM, we train a new position-centered SAE on the full training split of 979,946 synthetic plots, 9,469 training photographs from \href{https://s3.amazonaws.com/fast-ai-imageclas/imagenette2-160.tgz}{Imagenette} (160-pixel version), and independently generated uniform 8-bit grayscale pixel noise. All training images use the native one-row strip geometry. Photographs are cropped and converted to grayscale, with widths sampled from the plot corpus, and each noise image matches its corresponding photograph in size.

\paragraph{Sampling tokens.}
We make one pass through the plot training set and sample photographs and noise with replacement. Each full update uses 2,048 plot tokens, 1,024 photograph tokens, and 1,024 noise tokens. Position centers use the same domain weights (50\%, 25\%, 25\%), renormalized over domains present at each position. The architecture, optimizer and reconstruction objective follow Appendix~\ref{app:stage1}.

\section{Selecting and evaluating a plot direction}
\label{app:steering-eval}

\paragraph{Choosing a search scale.}
We ask whether an image shows a time-series line plot or a natural photograph.
We normalize the scores over the two choices and average over both assignments of answer letters.
Using 600 matched validation triplets, we score each feature by the smaller of its two oriented AUROCs for distinguishing plots from photographs and plots from noise, using mean activation over tokens.
The median nonzero activation of the leading feature in its preferred domain defines the scale $b$.

\paragraph{Choosing a direction.}
We use gradients of the plot-choice probability on two independent plots to rank signed decoder directions at norm $2b$.
We apply the 64 highest-ranked candidates to 24 further plots and choose the direction giving the largest mean increase in plot-choice probability.
The selected feature indices and signs are $+2283$ for Qwen, $+9171$ for Gemma, and $+5720$ for LLaVA.

\paragraph{Steering strengths.}
Plot recognition alone determines each model's signed unit direction $d$.
We estimate the root mean square norm $r$ of position-centered tokens on 600 separate plots.
The values of $r$ are 4.022 for Qwen, 27.626 for Gemma, and 8.121 for LLaVA.
Holding $d$ fixed, we apply the same shift to every visual token $x_t$ at each of three strengths,
\begin{equation}
 x'_t=x_t+\alpha d,\qquad \alpha\in\{0.10r,0.20r,0.30r\}.
 \label{eq:steering}
\end{equation}

\paragraph{Evaluation.}
We evaluate each model without steering and at all three strengths on the same 397 TimeSeriesExam questions, using 32-bit precision and batches of four.
Excluding templates 2, 21--25, 41, 42, 51, and 54, which require the scale lost in normalization, leaves 328 questions.
Table~\ref{tab:steering-sweep} reports the results of this exploratory comparison.
To estimate pointwise 95\% intervals for the gains, we draw 10,000 bootstrap samples of the base series, keeping each series' questions and paired predictions together.

\begin{table}[!htbp]
\caption{Correct answers before and after steering on the 328 scale-independent questions and the full set of 397 questions. Accuracy gains and 95\% intervals are in percentage points on the 328 questions.}
\label{tab:steering-sweep}
\label{tab:steering-results}
\centering
\footnotesize
\setlength{\tabcolsep}{2.1pt}
\begin{tabular}{@{}lrrrr@{}}
\toprule
Model & $\alpha/r$ & 328 items & 397 items & Gain [95\% interval]\\
\midrule
Qwen & 10\% & $175\to178$ & $198\to200$ & $0.91\ [-0.91,2.76]$\\
 & 20\% & $175\to183$ & $198\to205$ & $2.44\ [-0.60,5.42]$\\
 & 30\% & $175\to179$ & $198\to203$ & $1.22\ [-2.14,4.57]$\\
\midrule
Gemma & 10\% & $156\to163$ & $178\to186$ & $2.13\ [0.31,4.24]$\\
 & 20\% & $156\to163$ & $178\to184$ & $2.13\ [-0.62,5.03]$\\
 & 30\% & $156\to166$ & $178\to186$ & $3.05\ [-0.30,6.40]$\\
\midrule
LLaVA & 10\% & $180\to180$ & $206\to206$ & $0.00\ [-1.22,1.22]$\\
 & 20\% & $180\to182$ & $206\to207$ & $0.61\ [-0.90,2.13]$\\
 & 30\% & $180\to181$ & $206\to206$ & $0.30\ [-1.52,2.13]$\\
\bottomrule
\end{tabular}
\end{table}

\section{Potential risks}
\label{app:risks}

Our experiments show that manipulating a single SAE feature can cause a VLM to report a temporal pattern that is absent from the input, even when the model originally answers correctly.
Such interventions could be misused to induce misleading interpretations of time series without altering the underlying data or its visual presentation.
This is particularly concerning in applications where decisions depend on the interpretation of temporal trends, such as medical monitoring or financial analysis.
In such settings, we recommend independently verifying model judgments against the underlying numerical data.

\section{Scientific artifacts}
\label{app:artifacts}

\paragraph{Models.}
We use three frozen VLMs:
the Qwen Team's \href{https://huggingface.co/Qwen/Qwen3.5-4B}{Qwen3.5-4B},
Google DeepMind's \href{https://huggingface.co/google/gemma-4-E4B-it}{Gemma 4 E4B IT},
and \href{https://huggingface.co/lmms-lab-encoder/LLaVA-OneVision-2.5-4B-Instruct}{LLaVA-OneVision-2.5-4B-Instruct} by \href{https://huggingface.co/papers/2612.38897}{Xie et al.\ (2026)}.
All three model cards list Apache 2.0.

\paragraph{Data.}
We use the \href{https://github.com/moment-timeseries-foundation-model/TimeSeriesExam/tree/8b041cb9bc93e903cd9d374769b6da7ec5ab857a}{TimeSeriesExam generator} and \href{https://huggingface.co/datasets/AutonLab/TimeSeriesExam1}{English evaluation questions}~\citep{tsexam}, both released under the MIT license.
For anomaly localization, we use numerical windows and anomaly labels from \href{https://wu.renjie.im/research/anomaly-benchmarks-are-flawed/}{KDD-TSAD}~\citep{wu2021current}.
The release page specifies no redistribution license.

For plot recognition, we use photographs from Jeremy Howard's \href{https://github.com/fastai/imagenette}{Imagenette}, a ten-class subset of \href{https://image-net.org/static_files/papers/imagenet_cvpr09.pdf}{ImageNet (Deng et al., 2009)}.
The Imagenette repository lists Apache 2.0.
The \href{https://www.image-net.org/download}{ImageNet access terms} restrict use of the database to noncommercial research and education.

\paragraph{Intended use.}
We use the photographs only for plot recognition research.
Our SAEs and steering directions let us study how VLMs interpret plots.
We release no code, data, or model weights with this submission.

\paragraph{Synthetic data.}
SAE training uses unlabeled plots.
In our controlled experiments (Appendices~\ref{app:extra}--\ref{app:cycles}), the generator determines the target labels, including the location of an inserted spike, the sign of a trend, and the waveform added to noise.
Human validation is unnecessary for these labels because they describe the signal components we generate, irrespective of how clearly a viewer can discern them.

\section{Computational resources and implementation}
\label{app:compute}

\paragraph{Model size and compute.}
The frozen Qwen, Gemma, and LLaVA checkpoints contain approximately 4.66, 8.00, and 5.25 billion parameters, respectively, including the visual components.
Each SAE has 52.44 million trainable parameters.
During the main experimental campaign, we ran concurrent jobs on a shared NVIDIA L40.
The scheduler recorded approximately 97 hours with at least one GPU job running, including exploratory runs.
We count overlapping jobs once.
This estimate covers the main campaign and excludes earlier development and runs outside the scheduler.

\paragraph{Implementation.}
For SAE training we used \href{https://pytorch.org/}{PyTorch 2.10.0} with CUDA 12.6 and loaded the frozen models with \href{https://github.com/huggingface/transformers/tree/v5.8.1}{Transformers 5.8.1}.
Our preprocessing code computes the mean and population standard deviation of each series in double precision, floors the standard deviation at $10^{-6}$, and clips the standardized values to $[-5,5]$.
We draw each plot at four times the target resolution along both axes and downsample it with the Lanczos filter in \href{https://pillow.readthedocs.io/}{Pillow 12.1.1}.

\paragraph{Reporting.}
We report results for fixed SAE checkpoints.
The paired bootstrap intervals in Appendices~\ref{app:cycles} and~\ref{app:steering-eval} quantify variation across test triplets and base series, respectively.
They do not measure variation across training seeds.

\end{document}